\documentclass{article}

\usepackage[dblblindworkshop,final]{neurips_2026}
\workshoptitle{Resource-Aware Agentic AI (RAAAI)}
\usepackage{times}
\usepackage{latexsym}

\usepackage[utf8]{inputenc}
\usepackage[T1]{fontenc}

\usepackage{float}
\usepackage{hyperref}
\usepackage{url}
\usepackage{booktabs}
\usepackage{amsmath,amssymb,amsfonts}
\usepackage{nicefrac}
\usepackage{microtype}
\usepackage{xcolor}
\usepackage{colortbl}
\usepackage{xspace}
\usepackage{graphicx}
\usepackage{multirow}

\definecolor{MARGENTOrange}{HTML}{E86F0C}
\definecolor{MARGENTGray}{HTML}{777777}
\definecolor{MARGENTGreen}{HTML}{4F8A2F}
\definecolor{MARGENTTeal}{HTML}{078E88}

\usepackage{tcolorbox}
\tcbuselibrary{breakable,skins}
\definecolor{PromptBlue}{HTML}{245C93}
\definecolor{PromptBackground}{HTML}{F0F6FC}
\newtcolorbox{promptinner}[2][]{enhanced,breakable,
  colback=PromptBackground,colframe=PromptBlue,colbacktitle=PromptBlue,
  coltitle=white,fonttitle=\small\bfseries,fontupper=\small,fontlower=\small,
  title={#2},title after break={#2 (continued)},
  boxrule=0.6pt,arc=1.5mm,left=5pt,right=5pt,top=5pt,bottom=5pt,
  before skip=7pt,after skip=7pt,
  before upper={\raggedright\setlength{\parindent}{0pt}\setlength{\parskip}{0pt}},
  before lower={\raggedright\setlength{\parindent}{0pt}\setlength{\parskip}{0pt}},#1}

\providecommand{\nolinenumbers}{}
\providecommand{\linenumbers}{}
\newenvironment{promptbox}[2][]
  {\par\nolinenumbers\begin{promptinner}[#1]{#2}}
  {\end{promptinner}\par\linenumbers}

\newcounter{algorithm}
\newcommand{\method}{\mbox{MARGENT}\xspace}

\title{
\textsc{MARGENT}:
Measuring the Marginal Value of Delegation in Agentic Systems
}

\author{%
Yuning Yang\textsuperscript{1,}\thanks{Equal contribution.}\quad
Jingxuan Li\textsuperscript{2,*}\quad
Yizhou Zhao\textsuperscript{1}\quad
Linfan Zhang\textsuperscript{1}\\
\bfseries Longhao Jin\textsuperscript{3,}\thanks{This research, including all access of models and datasets and development of code, was done in Longhao's personal capacity and does not represent the views of Meta.}\quad
Manling Li\textsuperscript{2}\quad
Han Liu\textsuperscript{2}\quad
Ying Nian Wu\textsuperscript{1}\\
{\normalfont\textsuperscript{1}University of California, Los Angeles}\\
{\normalfont\textsuperscript{2}Northwestern University\qquad\textsuperscript{3}Meta AI}
}

\begin{document}
\maketitle
\raggedbottom

\begin{abstract}
Agentic systems increasingly rely on specialized agents to improve reasoning,
but each additional interaction consumes computation and may leave an answer
unchanged or even corrupt a correct one. Existing systems often follow fixed
interaction patterns or select calls using query features and model confidence.
These signals do not directly establish whether another agent can improve the
candidate answer already under consideration. This raises a fundamental
question: \emph{When is additional intelligence worth it?}
We introduce \method, a trainable framework for a manager that must either
commit to its current answer or delegate to a sub-agent. By comparing
commitment and delegation from the same manager-generated state, \method
measures the marginal value of a call and distills shortest successful
branches into supervision for useful delegation and timely stopping.
Re-collecting these branches after manager updates extends the same principle
to recursive self-improvement. Across four reasoning benchmarks, the best
single-call oracle captures 91.7\% of the measured multi-call oracle gain
on average. Trained managers improve their own pre-delegation accuracy by
17.1 percentage points with 0.53 sub-agent calls per question. On development
data, roughly one selected call matches three forced calls on MMLU-Pro and
outperforms them on AQuA-RAT. Iterative experiments further examine how
refreshing supervision adapts delegation to a changing manager.
These results support allocating additional computation according to its
marginal value at the current reasoning state, with both useful calls and
timely commitment learned from measured outcomes.
\end{abstract}

\section{Introduction}
\label{sec:intro}

Agentic systems coordinate specialized components to improve reasoning
\citep{wu2024autogen,hong2024metagpt,du2024multiagentdebate}.
Each delegation, however, consumes computation and can introduce errors:
a sub-agent may repeat existing work, supply misleading evidence, or
overturn a correct answer \citep{cemri2025mast,eo2025down}.

\begin{figure}[t]
\centering
\includegraphics[width=\textwidth]{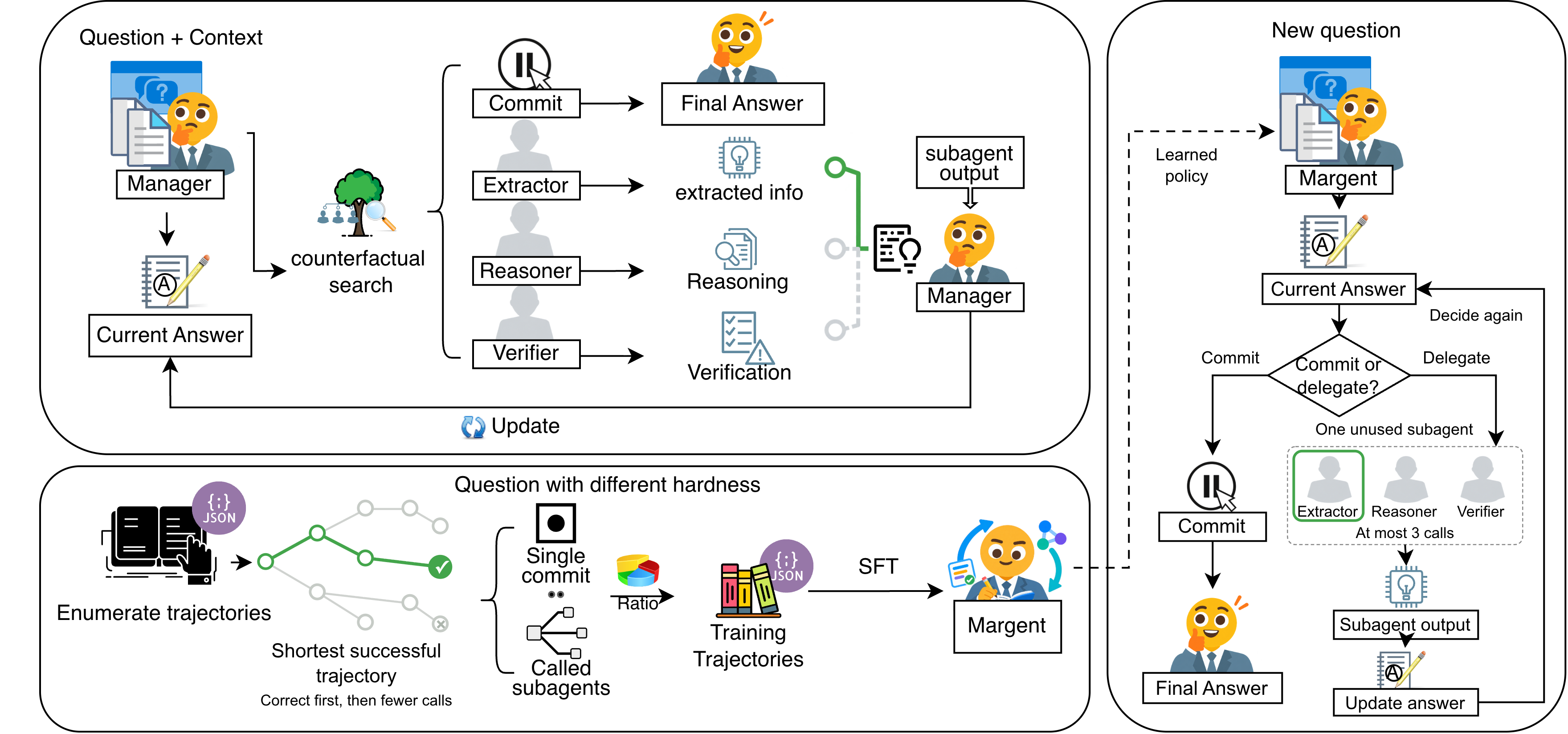}
\caption{\method measures, distills, and applies the value of delegation.
\textbf{Top left:} commitment and sub-agent calls branch from the same
manager state; after each call, the manager updates its candidate.
\textbf{Bottom left:} the shortest successful path supplies a training
trajectory, including immediate commitment when the candidate is already
correct. The commit-to-rescue ratio controls the training mixture.
\textbf{Right:} the learned manager chooses whether to commit or delegate to
an unused sub-agent, with at most three calls. Gold answers are used for
branch selection during collection, not at inference.}
\label{fig:framework}
\end{figure}

Many systems follow fixed interaction patterns. Selective methods adapt
teams, prune communication, route queries, or gate interactions using
confidence \citep{liu2024dylan,zhang2025agentprune,yue2025masrouter,eo2025down}.
Yet these signals do not establish whether a call will improve the answer
already under consideration. A low-confidence answer may be beyond the
available sub-agents, while a confident answer may contain a repairable
error. This raises a fundamental question: \emph{When is additional
intelligence worth it?}

We study this question through a manager that either commits to its current
candidate or delegates to a sub-agent, revises the candidate, and decides
again. We introduce \method to measure delegation value by comparing commitment
and delegation branches from the same question, history, and candidate
(Figure~\ref{fig:framework}). Their correctness reveals whether a call
repairs, preserves, or damages the answer. Gold labels score branches during
collection and are never available to the deployed manager.

Turning these measurements into supervision requires distinguishing useful
calls from unnecessary ones. Terminal correctness alone cannot do so when
both commitment and delegation succeed. \method selects a shortest
successful path: a correct candidate supplies a direct-commit target;
an incorrect candidate supplies a shortest measured rescue when one exists.
Only the manager is fine-tuned, learning both delegation and stopping while
the sub-agents remain frozen. As an updated manager may need different
assistance, we extend this procedure to recursive self-improvement by
re-collecting branches and refreshing the same supervision.

Across MedQA, MMLU-Pro, GPQA, and AQuA-RAT, the best single-call oracle
captures 91.7\% of the measured multi-call gain on average. Trained managers
improve their own pre-delegation accuracy by 17.1 percentage points with
0.53 calls per question on collection-disjoint evaluations. Behavioral and iterative analyses examine how candidate information, stopping
supervision, and refreshed trajectories shape this accuracy--cost trade-off.

Our contributions are:
\begin{itemize}
\item A paired intervention procedure that measures the marginal value of
 delegation relative to commitment from the same candidate state.
\item A trainable delegate-or-commit framework that distills shortest
 successful trajectories and refreshes them as the manager changes.
\item Empirical evidence on short-path value and learned answer repair,
 with analyses of candidate information, call selection, and stopping.
\end{itemize}

\section{Related work}
\label{sec:related}

\paragraph{Selective collaboration.}
Debate and role-based workflows organize interactions among language-model
agents \citep{du2024multiagentdebate,hong2024metagpt,chan2024chateval}.
DyLAN adapts team composition, AgentPrune removes redundant communication,
and MasRouter selects collaboration modes and model configurations
\citep{liu2024dylan,zhang2025agentprune,yue2025masrouter}.
Debate Only When Necessary gates interaction using confidence
\citep{eo2025down}. These methods reduce indiscriminate collaboration;
\method targets the supervision signal for deciding whether a particular
call improves an existing candidate answer.

\paragraph{Routing and deferral.}
Learning to defer selects whether to predict or rely on experts
\citep{mozannar2020defer,verma2023multipledefer}; model cascades and LLM routing
balance response quality and cost \citep{chen2023frugalgpt,ong2024routellm}. AgentRouter learns task-aware agent
weights from a graph linking queries, entities, and agents, then aggregates
agent outputs \citep{zhang-etal-2026-agentrouter}. ACE-Router learns
history-aware tool and agent selection from synthesized trajectories
\citep{yao-etal-2026-ace}. We measure the change in correctness between commitment and delegation
from a shared candidate-conditioned state. Sub-agents return intermediate signals, and
the manager retains responsibility for the final answer.

\paragraph{Learning and diagnosing interaction.}
MALT, MAPoRL, and AgentFlow train components or planners using outcome
feedback \citep{motwani2025malt,park2025maporl,li2026agentflow}.
Coordination introduces additional error pathways \citep{cemri2025mast};
AgentAsk uses selective clarification at message handoffs
\citep{lin-etal-2026-agentask}, and broader delegation work studies
capability, cost, and monitoring \citep{tomasev2026intelligent}.
\method instead learns when to delegate or commit within a fixed
sub-agent pool, connecting agent selection to answer revision and stopping.

\paragraph{Success-filtered self-training.}
STaR learns from generated reasoning that reaches correct answers
\citep{zelikman2022star}; ReST$^{\mathrm{EM}}$ alternates generation,
success filtering, and fine-tuning \citep{singh2024restem}.
\method uses paired delegate-or-commit branches and shortest-success
selection, including zero-call targets, to supervise calling and stopping
through SFT. Re-collection updates these targets as the manager changes.

\section{Measuring and learning delegation value}
\label{sec:method}

\method has two stages. First, it evaluates commitment and each
available delegation from the same manager-generated reasoning state, measuring
whether a sub-agent changes the correctness of the current candidate answer.
Second, it selects a shortest successful trajectory among the measured branches and distills it
into supervision for learning a delegate-or-commit policy. This design
separates measuring the benefit of delegation from learning when
to delegate (Figure~\ref{fig:framework}).

\subsection{Delegate-or-commit interface}
\label{sec:interface}

For a question $x$, let the state at turn $t$ be
$s_t=(x,h_t,\hat{y}_t,U_t)$, containing the interaction history $h_t$, the
manager's current candidate answer $\hat{y}_t$, and the set $U_t$ of
sub-agents already used. The manager policy $\pi_\theta$ chooses
\begin{equation}
u_t\in\mathcal{U}(s_t)=\{\texttt{commit}\}\cup
\{\texttt{delegate}(a):a\in\mathcal{A}\setminus U_t\},
\label{eq:actions}
\end{equation}
where $\mathcal{A}$ is the set of available sub-agents. A commitment terminates
the trajectory and submits $\hat{y}_t$ as the final answer. A delegation adds
the selected sub-agent's output to $h_t$, after which the manager revises its
candidate answer and chooses again.

The interface permits any finite collection of sub-agents. In our experimental
instantiation,
$\mathcal{A}=\{\textsc{Extractor},\textsc{Reasoner},\textsc{Verifier}\}$.
The Extractor identifies decision-relevant facts and their polarity, the
Reasoner decomposes the problem and identifies missing reasoning steps, and the
Verifier audits the current candidate answer. The sub-agents are frozen and
return structured decision signals rather than a choice label or final answer;
the manager retains control of both answer revision and final commitment.
Each sub-agent can be called at most once, so a trajectory in our setting
contains at most three delegations.

The Extractor and Reasoner receive the question, choices, and optional context.
The Verifier additionally receives the current candidate's choice key, enabling an audit
of a specific hypothesis. Appendix~\ref{app:prompts} gives the core
instructions. The following paired interventions provide the training signal
for deciding when these roles are useful.

\subsection{Interventional marginal-value measurement}
\label{sec:measure}

Let
$C(s_t,\texttt{commit})\in\{0,1\}$ indicate whether committing the current
candidate answer is correct. For a one-step delegation probe, we force the
manager to delegate to sub-agent $a$, expose its response to the manager, and
then force the manager to revise and commit without another delegation. Denote
the correctness of this branch by
$C(s_t,\texttt{delegate}(a))$. The marginal value of delegating to $a$ at
state $s_t$ is
\begin{equation}
\Delta(s_t,a)=C(s_t,\texttt{delegate}(a))-C(s_t,\texttt{commit})
\in\{-1,0,+1\}.
\label{eq:marginal}
\end{equation}
A value of $+1$ is a \emph{rescue} (correction), $0$ means that the delegation does not
change correctness, and $-1$ is a \emph{corruption}. Thus, marginal value is
specific to both the current reasoning state and the selected sub-agent, rather
than being determined by the query or sub-agent identity alone. The quantity
measures the effect of the complete delegation operation---calling the
sub-agent, revising the candidate answer, and committing---under the fixed
revision protocol; it is not an intrinsic measure of sub-agent capability.

For each training question, the manager first uses greedy decoding to produce an
initial candidate answer without delegation. From this shared root state,
data collection forces direct commitment and delegation to each available
sub-agent. The gold answer is used only to score the resulting terminal
branches and is never shown to the manager or sub-agents.

We also evaluate ordered sequences of distinct sub-agents up to depth
$D\leq3$. For an incorrect initial answer, search stops after evaluating
all sequences at the first successful depth. For an initially correct
answer, one-step probes are sufficient to measure corruption, since
commitment is already the shortest successful choice.
Appendix~\ref{app:collection} gives the collection algorithm.

A one-call effect does not determine the value of every longer sequence:
a call with $\Delta=0$ can still enable a later rescue. We therefore select
training targets using terminal sequence outcomes.

\subsection{Marginal-value distillation}
\label{sec:distill}

Let $\Sigma(s)$ contain the measured sequences from root $s$, including
immediate commitment $\epsilon$, and let $c_\sigma$ denote their terminal
correctness. Define the successful subset and shortest successes as
\begin{equation}
\begin{aligned}
\Sigma^+(s)&=\{\sigma\in\Sigma(s):c_\sigma=1\},\\
\Sigma^*(s)&=\operatorname*{arg\,min}_{\sigma\in\Sigma^+(s)}|\sigma|.
\end{aligned}
\label{eq:shortest}
\end{equation}
We take the argmin of an empty set to be empty. If commitment is correct,
$\Sigma^*(s)=\{\epsilon\}$ because it has length zero. Otherwise,
we sample one shortest successful sequence uniformly from $\Sigma^*(s)$,
using a fixed example-specific seed for ties.

A correct candidate answer therefore produces a direct-commit target. An
incorrect candidate answer produces one sampled shortest rescue if at least
one measured delegation sequence succeeds. States for which no measured
sequence succeeds do not produce a routing label: the observations establish
neither a successful delegation target nor a correct final answer. This
avoids teaching direct commitment merely because every measured alternative
also fails.

Each selected trajectory supervises the manager's delegation decisions
and final commitment. To prevent the training set from
being dominated by directly correct examples, we cap the number of commit
trajectories at $\rho$ times the number of rescue trajectories; we treat
$\rho$ as a data-construction hyperparameter and sweep it in
Section~\ref{sec:experiments}. Supervised fine-tuning on these selected
trajectories produces the learned manager policy $\pi_\theta$. The objective supervises the manager's response tokens, including tool calls
and final commitments; preceding messages and sub-agent responses are masked
(Appendix~\ref{app:collection}). Intermediate drafts are also supervised,
including an incorrect draft before a successful rescue. SFT can therefore
change both the initial candidate and its subsequent revision. The sub-agents remain frozen. The single-pass procedure collects branches
once before manager training; Section~\ref{sec:rsi} examines repeated
collection as the manager changes.

This procedure imposes a lexicographic preference over measured successful
trajectories: correctness first, followed by fewer delegations among successful
paths. Unlike a scalarized per-call penalty, the trajectory target does not
require a numeric exchange rate between correctness and calls; $\rho$ still
controls how much direct-commit supervision is retained.

\subsection{Refreshing state-dependent supervision}
\label{sec:refresh-method}

Delegation targets depend on the manager: an update can make a useful call
unnecessary or a failed correction possible. Starting from the first
distilled manager $S_1$, dynamic supervision re-collects branches and
selects shortest successful trajectories for each subsequent SFT round;
static supervision reuses the initial labels. The sub-agent pool and
delegate-or-commit interface remain fixed.

We compare SFT-only iteration with Finite-Action GRPO (FA-GRPO) refinement
after each SFT round, retaining updates through development-set selection.
FA-GRPO computes group-relative advantages directly over finite choice
and routing actions (Appendix~\ref{app:rsi}). Section~\ref{sec:rsi} tests
whether refreshed targets improve on reused supervision.

\section{Experiments}
\label{sec:experiments}

We evaluate accuracy and calls (Section~\ref{sec:results}), short-path value
(Section~\ref{sec:oracle}), selection and stopping
(Section~\ref{sec:selectivity}), iterative supervision
(Section~\ref{sec:rsi}), and inference tokens (Section~\ref{sec:cost}).

\subsection{Experimental setup}

\paragraph{Tasks and models.}
We use MedQA \citep{jin2021medqa}, MMLU-Pro \citep{wang2024mmlupro},
GPQA \citep{rein2024gpqa}, and AQuA-RAT \citep{ling2017aqua}, covering
medical, broad-knowledge, scientific, and mathematical multiple-choice
reasoning. The manager is Qwen3.5-9B \citep{qwen2026qwen35}. Three role-specific LoRA
sub-agents \citep{hu2022lora}
from the same model family provide extraction, reasoning, and verification.
Branch probes and sub-agent responses use greedy decoding.
Each benchmark has its own collection and manager training run.

\paragraph{Data and model selection.}
We collect 400 root states per task, except GPQA with 200. Maximum search
depth is three for MedQA and AQuA-RAT, and two for MMLU-Pro and GPQA.
We vary the commit-to-rescue cap $\rho\in\{0,0.5,1,2,3\}$, with an additional
condition retaining all commits. Depth, $\rho$, and checkpoint selection
precede the final MedQA, MMLU-Pro, and AQuA-RAT evaluations.
All four evaluation pools are disjoint from collection; GPQA-Diamond-100
also serves as its development pool. Fixed-role comparisons and ablations use
development data. Appendix~\ref{app:details} gives pool sizes and the
evaluation protocol.

\begin{table}[!htbp]

\centering
\small
\setlength{\tabcolsep}{6pt}
\begin{tabular*}{\textwidth}{@{\extracolsep{\fill}}lrrrrr@{}}
\toprule
Task & $n$ & Candidate & \method & Gain (pp) & Calls \\
\midrule
MedQA      & 500 & 73.4 & \textbf{79.8} & +6.4  & 0.460 \\
AQuA-RAT   & 254 & 37.4 & \textbf{76.8} & +39.4 & 0.780 \\
MMLU-Pro   & 500 & 49.6 & \textbf{60.2} & +10.6 & 0.352 \\
GPQA$^\dagger$ & 100 & 42.0 & \textbf{54.0} & +12.0 & 0.510 \\
\midrule
All four & -- & 50.6 & 67.7 & +17.1 & 0.526 \\
Excluding GPQA & -- & 53.5 & 72.3 & +18.8 & 0.531 \\
\bottomrule
\end{tabular*}
\caption{Candidate-to-final accuracy on collection-disjoint pools (single runs). MedQA,
MMLU-Pro, and AQuA-RAT use checkpoints fixed before their final evaluation;
$^\dagger$GPQA-Diamond-100 also serves as its development pool and is excluded from the second macro average.
Accuracy and gains are in percent and percentage points, respectively. ``Candidate'' is the answer the same manager would submit before its first
delegation. This is a within-policy repair comparison, not a comparison
with an independent no-tool baseline.}
\label{tab:test}
\end{table}

\paragraph{Comparisons and metrics.}
We compare the learned policy with its own pre-call candidate, always
calling the Verifier, and forcing all three roles. The latter two use the
same manager and sub-agent pool; the always-Verifier baseline does not supply
the pre-call candidate to its audit. These are workflow comparisons, not matched-input routing baselines.
Candidate removal holds the calling policy fixed, and replay compares
allocation with the role and call budget fixed.
The oracle selects the best measured branch using gold labels and is used
only to analyze available value. We report exact-match accuracy and mean
sub-agent calls, with equal weighting across tasks. Calls measure delegation
frequency. The iterative study additionally reports input-plus-output tokens
per question (Appendix~\ref{app:rsi-cost}); latency is not measured.
Appendix~\ref{app:metrics} defines the behavioral metrics.

\subsection{Accuracy and delegation frequency}
\label{sec:results}
\label{sec:locked}
\label{sec:tradeoff}

\paragraph{Improvement over the current candidate.}
On collection-disjoint questions (Table~\ref{tab:test}), accuracy rises
from 50.6\% for the manager's initial candidate to 67.7\% after selective
delegation, with 0.526 calls per question. All four tasks improve; AQuA-RAT
has the largest gain, from 37.4\% to 76.8\%. This within-policy comparison
measures the complete process of selecting calls and revising the same
manager's candidate. The development comparisons below examine
alternative accuracy--call trade-offs.

\paragraph{Comparing selected calls with forced collaboration.}
Higher-call policies average 73.2\% accuracy at 1.034 calls, compared with
73.6\% at three calls for forced-all delegation (Appendix Figure~\ref{fig:policy}).
MMLU-Pro matches the forced-all result with 1.065 calls, and AQuA-RAT
exceeds it by 5.9 points with 1.031 calls. Forced-all accuracy is higher by
1.5 points on MedQA and 6.0 on GPQA. GPQA also has the largest oracle
benefit from a second call, suggesting that early stopping is more costly
on this task. Thus the average result reflects two regimes: short selected
paths are sufficient on some tasks, while others benefit from longer
collaboration. All operating points are selected on development data. Fewer calls may
reflect successful stopping or missed rescues. We next examine short-path
value, then selection, audit quality, and stopping.

\subsection{Value of short delegation paths}
\label{sec:oracle}
\label{sec:roles}
\label{sec:analysis}

\begin{figure}[!htbp]
\centering
\includegraphics[width=\textwidth]{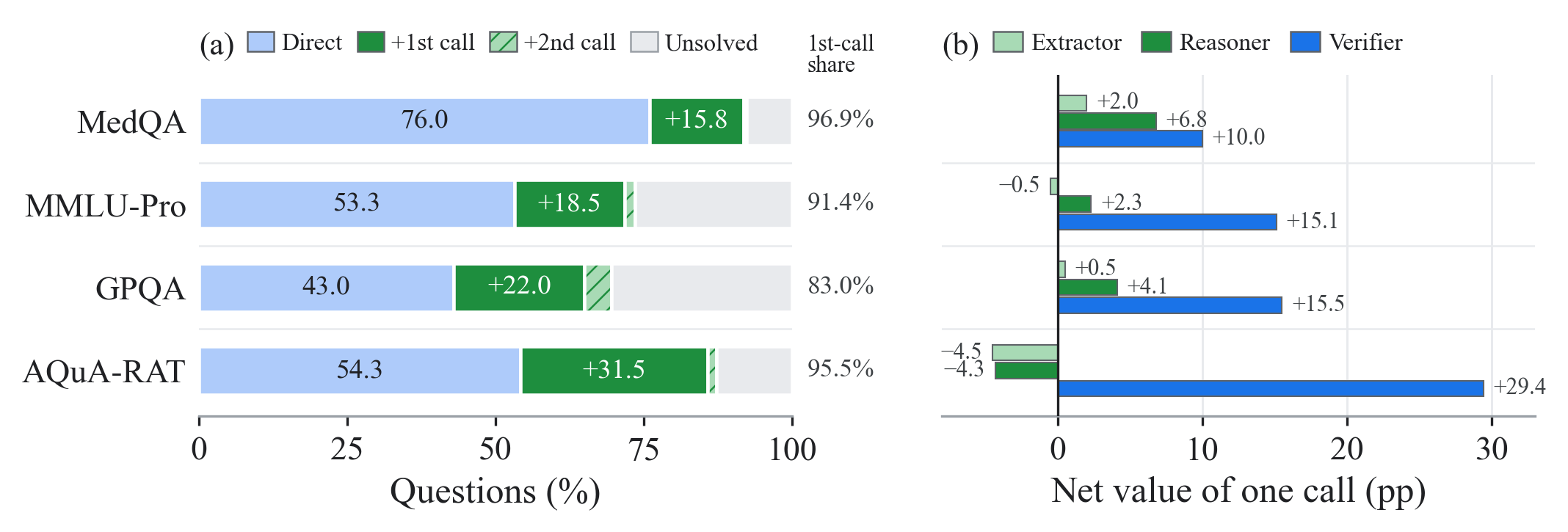}
\caption{Most available value is concentrated in short paths, but roles differ.
\textbf{(a)} Questions answered correctly by direct commitment, one call, or
an additional call; the first-call share is the fraction of total measured
oracle gain captured at depth one.
\textbf{(b)} Net accuracy change from one forced role call, relative to
commitment from the same candidate state. The Verifier is strongest on
average, while some roles have negative net value.
Exact values are in Tables~\ref{tab:oracle} and~\ref{tab:roles}.}
\label{fig:roles}
\end{figure}

\paragraph{One call captures most oracle gain.}
Figure~\ref{fig:roles}(a) compares immediate commitment ($A_0$), the best
one-call branch ($A_1$), and the best branch within the search depth ($A_D$).
The best single-call oracle captures 91.7\% of the measured gain on average and over
90\% on three tasks. A second call adds 0.5--4.5 accuracy points; a third
adds no oracle gain in the primary MedQA and AQuA-RAT collections.
The concentration of gain at depth one explains why short successful
trajectories can supply effective delegation targets. The oracle uses gold
labels to select branches; the learned manager must make this selection
from its current state.

\paragraph{The best role depends on the current problem.}
Figure~\ref{fig:roles}(b) shows the net value of each one-step intervention.
The Verifier is strongest on average, but the roles are not interchangeable:
the Reasoner adds 6.8 points on MedQA and loses 4.3 on AQuA-RAT, while the
Extractor is near zero or negative on most tasks. Moreover, the Reasoner
rescues 12 MedQA and 9 MMLU-Pro examples that the Verifier does not.
These rankings depend on the evaluated sub-agent checkpoints and role-specific
inputs: only the Verifier receives the candidate. Complementary rescues
provide alternative successful paths for learning selective delegation.
Appendix~\ref{app:collection} gives the
resulting distribution of commitment and rescue targets.

\begin{figure}[!htbp]
\centering
\includegraphics[width=0.80\textwidth]{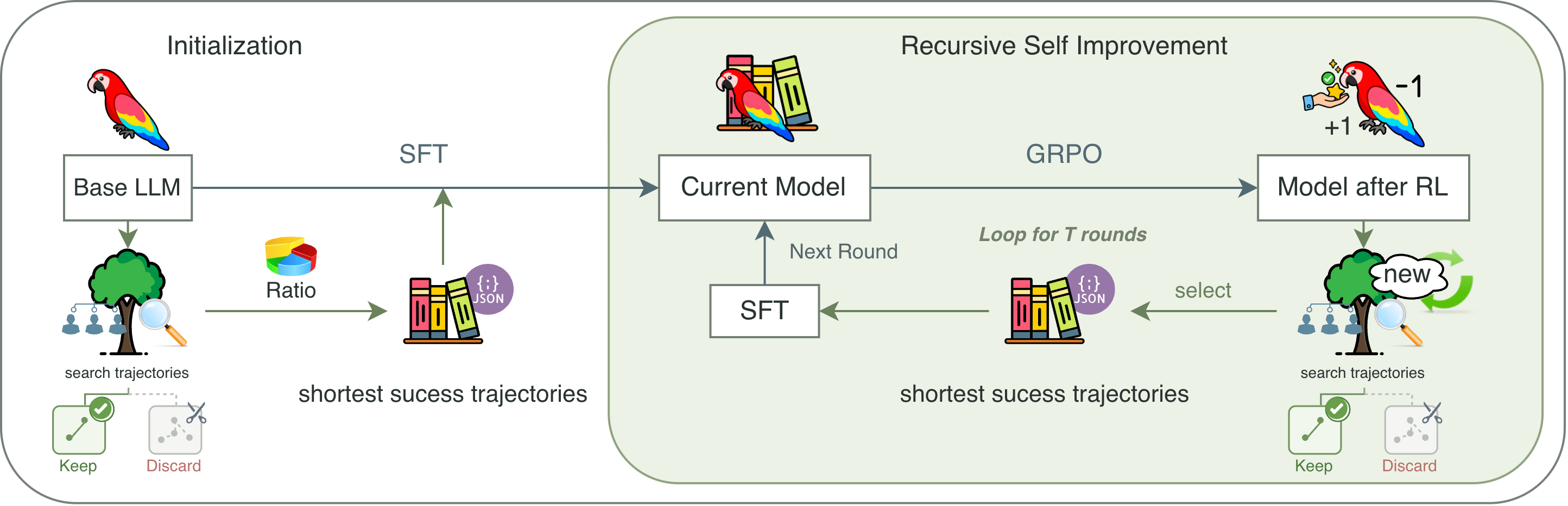}
\caption{Refreshing delegation supervision as the manager changes.
Initialization selects shortest successful trajectories for SFT; the
recursive stage repeats search and selection with updated managers.
Static training reuses the initial labels. The GRPO block denotes
finite-action reinforcement learning (FA-GRPO) after SFT; SFT-only
iteration omits it. Proposed FA-GRPO updates undergo development-set selection.
All rounds retain the same sub-agent pool and delegate-or-commit interface.}
\label{fig:rsi}
\end{figure}

\subsection{Candidate information, selection, and stopping}
\label{sec:selectivity}
\label{sec:ablations}

Useful delegation requires both finding repairable errors and avoiding damage
to correct answers. At the higher-call development points, corrections
account for 19.0--48.0\% of examples and corruption for 2.4--4.5\%
(Appendix~\ref{app:outcomes}). We examine three components of this process.

\paragraph{Selecting useful opportunities.}
With the role and call count fixed, the selected subset on MedQA achieves
higher accuracy than the central 95\% of 2,000 random-allocation replays.
MMLU-Pro and GPQA fall within their respective ranges
(Appendix~\ref{app:selection}). These are allocation distributions, not
trained-policy confidence intervals; evidence for useful selection is
strongest on MedQA.

\paragraph{Using the candidate in the audit.}
Removing only the candidate supplied to the Verifier on AQuA-RAT reduces
accuracy from 81.1\% to 74.0\% at the same call budget. Correction decreases
while corruption changes little. Holding routing fixed thus shows that
the current answer helps the Verifier produce useful repair evidence
(Appendix~\ref{app:outcomes}).

\paragraph{Learning when to stop.}
Increasing the commit cap $\rho$ reduces calls in every controlled pair.
On MedQA at depth two, calls fall from 1.000 to 0.405 while accuracy falls
from 85.0\% to 82.0\%; on MMLU-Pro at depth one, fewer calls accompany
higher accuracy. The trade-off is task-dependent, and changing $\rho$
also changes training-set size (Appendix~\ref{app:stopping}).

\begin{figure}[!htbp]
\centering
\includegraphics[width=0.80\textwidth]{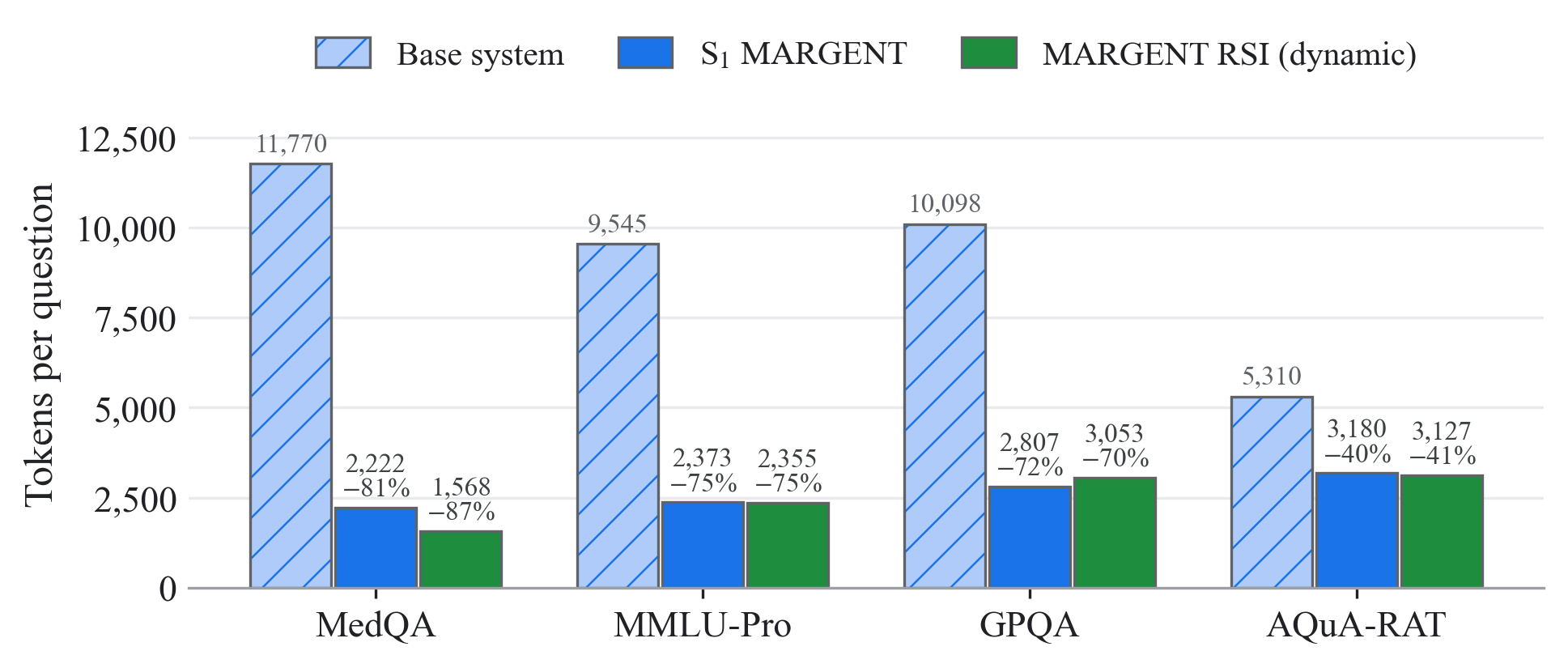}
\caption{Mean inference tokens per question for the base system, the first
distilled manager $S_1$, and round-three dynamic RSI with SFT+FA-GRPO. Counts
include input and output tokens; percentages indicate reductions relative
to the base system. Most of the reduction occurs during initial distillation.
Relative to $S_1$, further RSI reduces token use on MedQA, changes it little
on MMLU-Pro and AQuA-RAT, and increases it on GPQA.}
\label{fig:rsi-tokens}
\end{figure}

\subsection{Refreshing supervision as the manager changes}
\label{sec:rsi}

Because marginal value depends on the current manager, model updates may
change which trajectories should supervise the next update. A recursive
self-improvement (RSI) extension tests this implication of the same
candidate-conditioned formulation (Figure~\ref{fig:rsi}).

\paragraph{Static versus refreshed supervision.}
Starting from a first distilled manager $S_1$, static training reuses
initial labels, while dynamic training re-collects trajectories as the
manager changes. We compare SFT-only with SFT+FA-GRPO iterations; FA-GRPO updates
are retained only after development-set selection. The RSI study uses its own
$S_1$ and evaluation configurations (Table~\ref{tab:rsi-results}).

At round three (Appendix Table~\ref{tab:rsi-results}), dynamic SFT improves MMLU-Pro accuracy
by 6.4 points over static SFT ($p<0.001$, paired within one run).
MedQA retains the same accuracy with fewer calls; AQuA-RAT gains accuracy
with slightly more calls. GPQA does not improve. The full comparison
includes a higher-call Success condition with the highest accuracy on
three tasks; it represents a different operating point, not evidence
that dynamic training dominates (Appendix~\ref{app:rsi-results}).

Longer iteration is not uniformly beneficial: round-five dynamic SFT
underperforms round three on all three tasks evaluated at that round.
Appendix~\ref{app:rsi} gives the full trajectories, fixed-$S_1$ label
controls, and paired comparisons.

\subsection{Inference token use}
\label{sec:cost}
Figure~\ref{fig:rsi-tokens} reports inference token use. Round-three dynamic
RSI uses 41--87\% fewer tokens than the base system; initial distillation
saves 40--81\%. Relative to $S_1$, dynamic SFT+FA-GRPO reduces token use
from 2,222 to 1,568 on MedQA and changes it little on MMLU-Pro and
AQuA-RAT, but increases it from 2,807 to 3,053 on GPQA.

Appendix Table~\ref{tab:tokens-main} pairs the initial reduction with accuracy.
$S_1$ has lower accuracy than the base system on three tasks and higher
accuracy on GPQA; the complete round-three accuracies are in
Table~\ref{tab:rsi-results}. Token savings therefore characterize an accuracy--cost trade-off.
Appendix~\ref{app:rsi-cost} discusses latency and offline cost.

\section{Conclusion}
\label{sec:conclusion}

\method turns paired commitment and delegation outcomes into supervision
for delegating and committing. With frozen sub-agents, distilled managers
improve their own candidates using fewer than one call per question on
average. The oracle and behavioral analyses explain the value of short
interactions, while supervision refresh extends the approach to managers
whose delegation needs change.

\section*{Limitations}
Our experiments focus on multiple-choice reasoning with one manager model
family and three frozen sub-agent roles. Open-ended tasks require richer
success criteria, and larger agent pools may require selective branch
sampling. Most configurations use one training run; the multi-seed analysis
covers one MedQA setting. GPQA's evaluation pool also serves for development,
as specified in the evaluation protocol.

The resource analysis measures inference calls and tokens. Execution latency
and the offline costs of branch collection and training are outside these
measurements. Deployment-scale efficiency also depends on how these costs
are amortized across subsequent queries.

\clearpage
\bibliographystyle{plainnat}
\bibliography{references}
\clearpage
\appendix
\section{Collection and distillation}
\label{app:collection}

\subsection{Branch collection}

The collection procedure expands a shared manager state, so competing
branches start with the same question, history, and candidate answer.
Algorithm~\ref{alg:collect} specifies the stopping rule. Every branch at a
given depth is evaluated before checking for success, which preserves all
equally short successful sequences. The gold choice is used for scoring
and is not included in the messages sent to either the manager or the sub-agents.

\begin{figure}[!ht]
\begin{minipage}{\columnwidth}
\small
\hrule\vspace{4pt}
\refstepcounter{algorithm}\label{alg:collect}
\textbf{Algorithm \thealgorithm: Collect shortest successful trajectories}
\vspace{3pt}\hrule\vspace{5pt}
\textbf{Input:} Questions with gold labels, manager, frozen sub-agents
$\mathcal A$, maximum depth $D$, commit cap $\rho$.\par
\textbf{Output:} Commit and rescue trajectories for manager SFT.
\begin{enumerate}
\setlength{\itemsep}{2pt}\setlength{\parskip}{0pt}\setlength{\parsep}{0pt}
\item For each question, generate a candidate without delegation and score
immediate commitment.
\item Initialize the frontier with this root state.
\item For each depth $d=1,\ldots,D$:
\begin{enumerate}
\setlength{\itemsep}{2pt}\setlength{\parskip}{0pt}\setlength{\parsep}{0pt}
\item Extend every frontier state with each unused role.
\item Return the role's response to the manager; force revision and commitment,
then score the resulting answer.
\item After the entire depth is evaluated, stop if the root was correct or
any new branch succeeds. Otherwise use the new states as the frontier.
\end{enumerate}
\item If the root was correct, retain direct commitment. Otherwise choose one
shortest successful sequence, breaking ties uniformly with a fixed
example-specific seed. If none succeeds, retain no target.
\item Pool trajectories across questions. Retain all rescues and at most
$\lfloor\rho N_{\mathrm{rescue}}\rfloor$ direct commits.
\item Convert each retained trajectory into manager delegation turns and a final
commitment turn for supervised training.
\end{enumerate}
\vspace{2pt}\hrule
\end{minipage}
\end{figure}

With three roles used at most once, the search contains at most
$1+3+6+6=16$ ordered sequences, including commitment. Incorrect roots are
expanded only until the first successful depth; correct roots require only
one-step probes to measure corruption. Thus this count is an upper bound
on the number of sequences considered for a question, not a fixed inference
budget. The root draft is a choice key; the branch history retains prior
tool responses, without exposing the gold answer. The one-step value is
specific to both the called role and the manager's revision procedure.

\paragraph{Scaling with the role pool.}
\label{app:complexity}
For $m$ roles without reuse and depth $D\leq m$, the worst-case number
of ordered nonempty branches is
\begin{equation}
B(m,D)=\sum_{d=1}^{D}\frac{m!}{(m-d)!}.
\end{equation}
With reusable prefixes, these correspond to at most $B(m,D)$ role
invocations and the same number of manager revisions, plus one root
generation. Replaying every sequence from its root without reuse instead
requires up to $\sum_{d=1}^{D}d\,m!/(m-d)!$ invocations of each type.
For $m=D=3$, the respective bounds are 15 and 33; at $m=D=5$, they are
325 and 1,305. Early success reduces the explored tree. Caching can further
reduce repeated execution, but candidate-conditioned audits require cache
keys that include the candidate. These are analytical bounds, not measured
GPU time or token costs.

The stopping rule identifies the shortest successful depth, even though
later branches of solved roots are not expanded. It therefore supports
the measured shortest-path oracle, but not an exhaustive analysis of
harm or synergy along all longer paths.

\subsection{Which roots provide training targets?}

Table~\ref{tab:targets} partitions the primary collections by the shortest
successful path. Counts are derived from the collection sizes and oracle
accuracies in Table~\ref{tab:oracle}, before commit subsampling. Most rescued
roots require only one call. The remaining unsolved roots contribute neither
a delegation target nor an incorrect commitment target. This exclusion is
important: failure of the available roles does not turn an incorrect answer
into a successful stopping example. It also leaves states with no measured
rescue without direct policy supervision: this includes 106/400 MMLU-Pro
roots and 61/200 GPQA roots. Stopping behavior on such states is learned
only indirectly.

\begin{table}[!ht]
\centering\small\setlength{\tabcolsep}{3pt}
\begin{tabular}{lrrrr}
\toprule
 & Direct & \multicolumn{2}{c}{Rescue length} & No \\
\cmidrule(lr){3-4}
Task & correct & 1 & $\geq2$ & success \\
\midrule
MedQA & 304 & 63 & 2 & 31 \\
AQuA-RAT & 217 & 126 & 6 & 51 \\
MMLU-Pro & 213 & 74 & 7 & 106 \\
GPQA & 86 & 44 & 9 & 61 \\
\bottomrule
\end{tabular}
\caption{Root-state outcomes before trajectory balancing. Rows sum to the
corresponding collection size. ``No success'' is relative to the measured
search depth, not an assertion that the question is unsolvable.}
\label{tab:targets}
\end{table}

\subsection{Trajectory balancing and objective}

Let $N_{\mathrm{commit}}$ and $N_{\mathrm{rescue}}$ count initially correct
and rescued roots. For a finite cap $\rho$, we retain
\begin{equation}
N_{\mathrm{commit}}^{\mathrm{keep}}=
\min\{N_{\mathrm{commit}},\lfloor\rho N_{\mathrm{rescue}}\rfloor\}.
\end{equation}
Initially correct roots are subsampled with a fixed random seed, and all rescued roots
are retained. The cap applies to trajectories, not individual turns: a
rescue of length $k$ yields $k$ call targets and one final commitment target.
The ``all'' condition keeps every correct-root trajectory. Consequently,
$\rho=0$ removes immediate-commit examples but retains the final commitment
of every rescue trajectory.

For a context $h$ and target manager response $r$, training minimizes
token-level cross-entropy,
\begin{equation}
\mathcal L_{\mathrm{SFT}}=-\sum_{(h,r)\in\mathcal D}
\sum_{j=1}^{|r|}\log\pi_\theta(r_j\mid h,r_{<j}),
\end{equation}
with the usual normalization over supervised tokens. A target contains a
manager tool call or a draft-and-final commitment. Input messages and tool
responses are masked from the loss. A call target includes the draft key
that preceded that call, even if it was incorrect; only the terminal
answer is required to be correct. The objective does not regress
$\Delta$ or mask intermediate draft tokens. The correct final answer is copied from
the successful model-generated branch, rather than inserted into an
unsuccessful trajectory. In the single-pass setting, branches are not
re-collected after the manager update; Appendix~\ref{app:rsi} describes the
iterative extension.

If $N_k$ retained rescues have length $k$, the number of supervised manager
turns before token-length filtering is
\begin{equation}
N_{\mathrm{turns}}=N_{\mathrm{commit}}^{\mathrm{keep}}
+\sum_{k=1}^{D}(k+1)N_k.
\end{equation}
Consequently, varying $\rho$ changes both the mixture of actions and the
number of training turns. A fixed training recipe does not imply a fixed
number of updates or supervised tokens.

\section{Experimental details}
\label{app:details}

\subsection{Data and evaluation protocol}

Table~\ref{tab:splits} lists the sizes of the primary branch collections,
development pools, and final policy evaluations. MedQA has four choices,
MMLU-Pro ten, GPQA four, and AQuA-RAT five. The primary oracle analysis uses
depth three for MedQA and AQuA-RAT and depth two for MMLU-Pro and GPQA.
A separate GPQA depth-three collection is excluded from this comparison
because it uses different roots.

\begin{table}[!ht]
\centering\small\setlength{\tabcolsep}{3pt}
\begin{tabular}{lrrrr}
\toprule
Task & Collection & $D$ & Dev. & Eval. \\
\midrule
MedQA & 400 & 3 & 200 & 500 \\
MMLU-Pro & 400 & 2 & 200 & 500 \\
GPQA & 200 & 2 & 100 & 100$^\dagger$ \\
AQuA-RAT & 400 & 3 & 254 & 254 \\
\bottomrule
\end{tabular}

\caption{Dataset sizes and primary search depth $D$.
Collection counts refer to the branch analyses. $^\dagger$The GPQA evaluation
pool is also used for development. Collection disjointness does not by itself
establish development--evaluation disjointness.}
\label{tab:splits}
\end{table}

Checkpoints are fixed before the final MedQA, MMLU-Pro, and AQuA-RAT
runs. For MedQA, the selected seed is the one closest to the replicated
configuration's mean, rather than the best seed. GPQA-Diamond-100 is
collection-disjoint but also used for development. Final policy evaluations and development comparisons are identified
separately throughout the paper. Collection disjointness alone does not
establish development--evaluation independence.

\paragraph{Fixed-role comparisons.}
The always-Verifier baseline forces a single audit on each question. Forced-all uses the
order Extractor, Reasoner, Verifier. Both retain the same manager and role
pool as their corresponding learned-policy comparison. The always-Verifier
baseline does not pass the current candidate to the audit, whereas ordinary
policy calls request it. The candidate-removal experiment keeps the learned
policy checkpoint and call budget fixed, changing only that audit input.

\paragraph{Data separation.}
Four data roles matter: sub-agent SFT, manager branch collection, development
selection, and final evaluation. The counts in Table~\ref{tab:splits}
describe the latter three; they do not establish disjointness from the
sub-agent SFT examples. Such disjointness requires example-level identities,
rather than different configuration names alone. The GPQA development overlap is
explicitly retained in both single-pass and iterative results.

\paragraph{Comparison scope.}
The primary collection uses greedy probes and task-specific managers.
Single-pass final evaluations, low-call development policies, higher-call
development policies, replay controls, and iterative $S_1$ are distinct
conditions. A policy's pre-call candidate is an internal reference for
answer repair. Forced policies change the interaction workflow, and the
Verifier input is asymmetric; their difference from the learned policy
cannot be attributed to routing alone. The fixed Extractor--Reasoner--Verifier
order represents one workflow, not an order-invariant forced-all baseline.

\subsection{Exact values for the main comparisons}
\label{app:exact}

\begin{figure}[t]
\centering
\includegraphics[width=\textwidth]{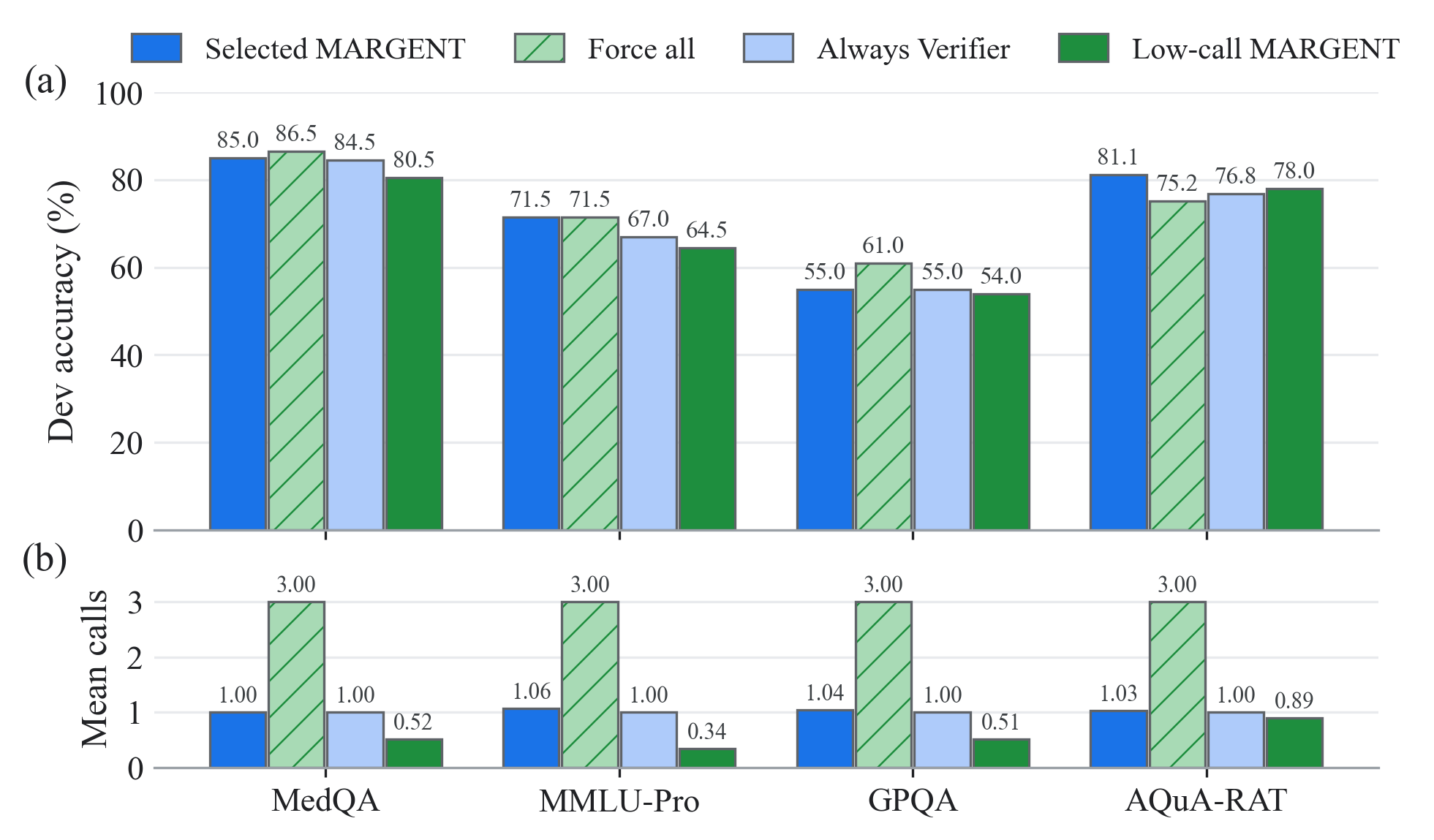}
\caption{Development accuracy and calling behavior for selected, low-call,
and forced policies. Forced-all is strongest on MedQA and GPQA; selected
paths match or exceed it on the other tasks. MedQA's low-call accuracy is
a three-seed mean; its 0.517 call probability equals mean calls only if
each question has at most one request. Other points are single runs.
The always-Verifier baseline omits the candidate input, so differences
cannot be attributed to routing alone. Exact values appear in Tables~\ref{tab:verifier} and~\ref{tab:budget}.}
\label{fig:policy}
\end{figure}

Tables~\ref{tab:oracle} and~\ref{tab:roles} give the collection-level values
in Figure~\ref{fig:roles}. Tables~\ref{tab:verifier} and~\ref{tab:budget}
report the development operating points in Figure~\ref{fig:policy}.
These configurations are distinct from the iterative study in
Appendix~\ref{app:rsi}.

\begin{table}[!ht]

\centering
\small
\setlength{\tabcolsep}{2pt}
\begin{tabular}{lrrrrr}
\toprule
Task & $n$ & $A_0$ & $A_1$ & $A_D$ & Gain@1 \\
\midrule
MedQA      & 400 & 76.00 & 91.75 & 92.25 & 96.9\% \\
AQuA-RAT   & 400 & 54.25 & 85.75 & 87.25 & 95.5\% \\
MMLU-Pro   & 400 & 53.25 & 71.75 & 73.50 & 91.4\% \\
GPQA       & 200 & 43.00 & 65.00 & 69.50 & 83.0\% \\
\midrule
Macro mean & --  & 56.63 & 78.56 & 80.63 & 91.7\% \\
\bottomrule
\end{tabular}
\caption{Oracle accuracy (\%) within each collection: $A_0$ commits, $A_1$ allows one call, and $A_D$ uses the maximum measured depth. Gain@1 is $(A_1-A_0)/(A_D-A_0)$.}
\label{tab:oracle}
\end{table}

\begin{table}[!ht]

\centering
\small
\setlength{\tabcolsep}{3pt}
\begin{tabular}{lrrr}
\toprule
Task & Extractor & Reasoner & Verifier \\
\midrule
MedQA      & \cellcolor{green!7}$+2.0$ & \cellcolor{green!13}$+6.8$ & \cellcolor{green!20}$\mathbf{+10.0}$ \\
MMLU-Pro   & \cellcolor{red!8}$-0.5$   & \cellcolor{green!8}$+2.3$ & \cellcolor{green!28}$\mathbf{+15.1}$ \\
GPQA       & \cellcolor{green!5}$+0.5$ & \cellcolor{green!10}$+4.1$ & \cellcolor{green!29}$\mathbf{+15.5}$ \\
AQuA-RAT   & \cellcolor{red!15}$-4.5$  & \cellcolor{red!14}$-4.3$  & \cellcolor{green!45}$\mathbf{+29.4}$ \\
\bottomrule
\end{tabular}
\caption{Net marginal value of one forced call, $100\bar\Delta_a$, in
percentage points. Positive values indicate more corrections than corruptions;
negative values indicate the reverse.}
\label{tab:roles}
\end{table}

\begin{table}[!ht]

\centering
\small
\setlength{\tabcolsep}{2pt}
\begin{tabular}{lrrrrr}
\toprule
& \multicolumn{2}{c}{\method} & \multicolumn{2}{c}{Always V.} & Saved \\
\cmidrule(lr){2-3}\cmidrule(lr){4-5}
Task & Acc. & Calls & Acc. & Calls & (\%) \\
\midrule
MedQA$^\dagger$ & 80.5 & 0.517 & 84.5 & 1.0 & 48.3 \\
MMLU-Pro   & 64.5 & 0.340 & 67.0 & 1.0 & 66.0 \\
GPQA       & 54.0 & 0.510 & 55.0 & 1.0 & 49.0 \\
AQuA-RAT   & 78.0 & 0.894 & 76.8 & 1.0 & 10.6 \\
\midrule
Mean$^\dagger$ & 69.3 & 0.565 & 70.8 & 1.0 & 43.5 \\
\bottomrule
\end{tabular}
\caption{Development comparisons with the always-Verifier baseline.
MedQA averages three seeds; other tasks use single runs.
$^\dagger$MedQA's 0.517 is reported as call probability. Its interpretation
as mean calls, and the derived savings and macro mean, require at most one
request per question (Appendix~\ref{app:metrics}).}
\label{tab:verifier}
\end{table}

\begin{table}[!ht]

\centering
\small
\setlength{\tabcolsep}{2pt}
\begin{tabular}{lrrrrr}
\toprule
& \multicolumn{2}{c}{Selected} & \multicolumn{2}{c}{Force all} & \\
\cmidrule(lr){2-3}\cmidrule(lr){4-5}
Task & Acc. & Calls & Acc. & Calls & $\Delta$Acc. \\
\midrule
MedQA      & 85.0 & 1.000 & 86.5 & 3.0 & $-1.5$ \\
MMLU-Pro   & 71.5 & 1.065 & 71.5 & 3.0 & $\phantom{-}0.0$ \\
GPQA       & 55.0 & 1.040 & 61.0 & 3.0 & $-6.0$ \\
AQuA-RAT   & 81.1 & 1.031 & 75.2 & 3.0 & $+5.9$ \\
\midrule
Mean & 73.2 & 1.034 & 73.6 & 3.0 & $-0.4$ \\
\bottomrule
\end{tabular}
\caption{Higher-call policies versus forced-all delegation on development sets,
using the same manager and sub-agent pool. Accuracy values are percentages.}
\label{tab:budget}
\end{table}

\paragraph{Delegation frequency.}
Low-call policies use 0.340, 0.510, and 0.894 calls on MMLU-Pro, GPQA,
and AQuA-RAT, versus one for the always-Verifier baseline (Appendix Figure~\ref{fig:policy}).
Accuracy declines on the first two and improves slightly on AQuA-RAT.
MedQA's three-seed accuracy is also lower; its 51.7\% call probability
must be distinguished from mean calls (Appendix~\ref{app:metrics}). These
comparisons describe different workflows because the always-Verifier baseline
omits the candidate input.

\subsection{Behavioral metrics}
\label{app:metrics}

Let $b_i$ and $f_i$ denote the correctness of a valid pre-call candidate and
the final answer, and let $k_i$ count requested sub-agent calls.
Final accuracy is averaged over all evaluated questions, with invalid
final answers scored as incorrect. Mean requests $E[k_i]$ and the fraction
with any request $P(k_i>0)$ are different statistics:
\begin{equation}
E[k_i]=P(k_i>0)+\sum_{j=2}^{K}P(k_i\geq j).
\end{equation}
They coincide only if no question has more than one request. Repeated or
failed requests can consume a call budget without a successful sub-agent
execution; the call count is therefore not a count of model executions.

When every question has a valid pre-call candidate, define call-associated changes
\begin{align}
R_c&=\frac{1}{N}\sum_i\mathbf{1}[k_i>0](1-b_i)f_i,\\
H_c&=\frac{1}{N}\sum_i\mathbf{1}[k_i>0]b_i(1-f_i).
\end{align}
The correction and corruption entries use the all-question denominator,
not the called subset. If $R_0,H_0$ are the corresponding no-call changes,
then
\begin{equation}
A_f-A_b=(R_c-H_c)+(R_0-H_0).
\end{equation}
Thus call-associated net repair equals the entire accuracy change only
when no-call changes have zero net effect and the initial and final denominators
match. Missing drafts require a separate coverage count; a draft first
appearing after a tool response is not a pre-call candidate. Aggregate
correction and corruption alone do not verify these conditions.

The call gap is
\begin{equation}
G=P(k_i>0\mid b_i=0)-P(k_i>0\mid b_i=1).
\end{equation}
Gold labels enter this diagnostic, not the policy input. A positive gap
indicates more calls on errors, without showing that the selected role
will help. Matched-budget replay further compares selected and random
subsets at a fixed role and number of calls.

\section{Additional analyses}
\label{app:selectivity}

\subsection{Correction and corruption}
\label{app:outcomes}

The prompt templates in Appendix~\ref{app:prompts} each include a
benchmark example with explicit choice keys.

Table~\ref{tab:policyoutcomes} reports correction and corruption rates,
including the mean calls for each configuration. Both rescue and corruption occur on every task.
AQuA-RAT has the largest correction fraction (0.480), while GPQA has a
smaller margin between correction and corruption (0.190 versus 0.040).
These opposing effects help explain why the learned policy realizes less
than the gain available to the oracle: unlike the oracle, it cannot discard its
unsuccessful branches after seeing the gold answer.

\begin{table}[!ht]

\centering
\small
\setlength{\tabcolsep}{3pt}
\begin{tabular}{lrrr}
\toprule
Task & Calls & Correction & Corruption \\
\midrule
MedQA      & 1.000 & 0.210 & 0.035 \\
MMLU-Pro   & 1.065 & 0.250 & 0.045 \\
GPQA       & 1.110 & 0.190 & 0.040 \\
AQuA-RAT   & 1.031 & 0.480 & 0.024 \\
\bottomrule
\end{tabular}
\caption{Answer changes at high-call development configurations. Correction and corruption are unconditional fractions of all examples,
not conditional rates among called examples. GPQA uses a separate
configuration from Table~\ref{tab:budget}, with 1.110 rather than 1.040 calls.}
\label{tab:policyoutcomes}
\end{table}

In the AQuA-RAT candidate-removal ablation, a $\rho=0$ checkpoint calls on
every example. Removing the candidate supplied to the Verifier lowers
accuracy from 81.1\% to 74.0\%. Correction falls from 0.480 to 0.409,
while corruption changes from 0.0240 to 0.0236.
For this ablation, the correction decrease of
0.071 and essentially unchanged corruption account for the 7.1-point
accuracy decrease, up to rounding. This numerical agreement is specific
to the comparison; the general decomposition also includes no-call changes
(Appendix~\ref{app:metrics}). The intervention concerns answer repair under a
fixed calling policy, consistent with the Verifier's role as an audit of
the manager's current hypothesis.

\subsection{Call selection at a fixed budget}
\label{app:selection}

\begin{table}[t]
\centering\small\setlength{\tabcolsep}{4pt}
\begin{tabular}{lrr}
\toprule
Task & Selected & Random 95\% interval \\
\midrule
MedQA & 82.0 & [75.0, 81.0] \\
MMLU-Pro & 59.5 & [54.0, 60.5] \\
GPQA & 51.0 & [44.0, 53.0] \\
\bottomrule
\end{tabular}
\caption{Accuracy (\%) under learned and random call allocation with the
role and call budget fixed. The interval is the central 95\% of 2,000 random-allocation replays, not a confidence interval for policy accuracy. Each task uses its own development configuration.}
\label{tab:replay}
\end{table}

At the selected development points, call gaps are 0.381 for MedQA, 0.296
for MMLU-Pro, 0.067 for GPQA, and 0.102 for AQuA-RAT. The small GPQA gap
indicates relatively little separation between correct and incorrect
candidates. In one depth-two GPQA configuration, 16\% of examples receive
more than one call.

Table~\ref{tab:replay} reports the matched-budget replay comparisons.
Each analysis fixes the role and number of calls, randomizes the called
subset, and recomputes accuracy over 2,000 resamples. The intervals describe
the random-allocation distribution; they are not confidence intervals for
the learned policy's test accuracy. The accuracy achieved by the learned allocation on MedQA exceeds its
interval; MMLU-Pro and GPQA fall within theirs. This supports useful subset selection on
MedQA while leaving the other two comparisons inconclusive.

\subsection{Commit supervision and seed variation}
\label{app:stopping}

Table~\ref{tab:ratio} varies the commit cap within fixed collection and
training settings. The $\rho=0$ policies call on every example and hence
have zero call gap. Adding correct-root commitment targets lowers call
frequency and creates separation between correct and incorrect candidates.
The effect on accuracy depends on the task: it improves in the depth-one
MedQA and MMLU-Pro pairs, but declines in the depth-two MedQA and AQuA-RAT
pairs. The cap therefore needs development selection rather than a single
ratio for all tasks.

\begin{table}[!ht]
\centering\small\setlength{\tabcolsep}{3pt}
\begin{tabular}{lrrrr}
\toprule
Task / depth & $\rho$ & Accuracy & Calls & Call gap \\
\midrule
MedQA / 2 & 0 & 85.0 & 1.000 & .000 \\
           & 3 & 82.0 & 0.405 & .474 \\
\addlinespace
MedQA / 1 & 1 & 80.5 & .700 & .299 \\
           & 2 & 82.5 & .560 & .381 \\
\addlinespace
MMLU-Pro / 1 & 1 & 64.0 & .475 & .289 \\
              & 2 & 65.0 & .390 & .296 \\
\addlinespace
AQuA-RAT / 3 & 0 & 81.1 & 1.000 & .000 \\
              & all & 68.5 & .626 & .195 \\
\bottomrule
\end{tabular}

\caption{Controlled commit-to-rescue comparisons on development data.
Each pair varies $\rho$ within a fixed collection and training recipe;
the resulting training-set sizes need not match.
``all'' retains every available commit example.}
\label{tab:ratio}
\end{table}

On MMLU-Pro at depth one, calls fall from 0.475 to 0.390 while accuracy
rises from 64.0\% to 65.0\%. Retaining all commits on AQuA-RAT reduces
calls by 37.4\% but loses 12.6 accuracy points. Changing $\rho$ changes
both label balance and training quantity, so these comparisons do not
separate their effects.

For one fixed MedQA SFT configuration, three training seeds give
an accuracy of $(80.5\pm1.0)\%$, with calls on
$(51.7\pm4.3)\%$ of questions
(mean $\pm$ sample SD; Table~\ref{tab:rsi-stats}A). The latter is a
call probability. Table~\ref{tab:verifier} reports this call probability as 0.517; interpreting it as mean calls additionally requires that
each question has at most one request. Seed variation is confined to this
MedQA configuration; other task-level operating points are single runs.

\subsection{Preliminary comparison across model backbones}
\label{app:scaling}
Before the marginal-value study, we compared cold-start, generic, and
task-specific multi-agent training with Qwen3-4B, Qwen3-8B, and Qwen3.5-9B.
Table~\ref{tab:scaling} reports the best variant's gain over its same-size
base model on development sets of 100--200 questions per task. Mean gains
fall from 20.0 to 16.2 to 4.8 points; GPQA's gain is zero at 9B.
The comparison concerns preliminary systems, not MARGENT across sizes;
both model generation and size vary.

\begin{table}[!ht]
\centering\small\setlength{\tabcolsep}{4pt}
\begin{tabular}{lrrr}
\toprule
Task & \shortstack{Qwen3\\4B} & \shortstack{Qwen3\\8B} & \shortstack{Qwen3.5\\9B} \\
\midrule
MedQA & +16.5 & +20.0 & +4.0 \\
GPQA & +13.0 & +6.0 & +0.0 \\
MMLU-Pro & +30.5 & +22.5 & +10.5 \\
\midrule
Macro gain & +20.0 & +16.2 & +4.8 \\
\bottomrule
\end{tabular}
\caption{Collaboration gains across Qwen backbones. Each cell is the
accuracy gain (percentage points) of the best preliminary multi-agent
variant over its same-size base model, selected on development data.}
\label{tab:scaling}
\end{table}

\section{Ethical considerations}
\label{app:ethics}
We evaluate reasoning on benchmarks; MedQA performance does not establish
clinical validity or suitability for patient care. Delegation can overturn
correct answers, so higher average accuracy does not guarantee reliability
on individual questions. The datasets, teacher outputs, and model artifacts
remain subject to their respective licenses and terms.

\makeatletter
\setlength{\@dblfptop}{0pt}
\setlength{\@dblfpsep}{18pt}
\setlength{\@dblfpbot}{0pt plus 1fil}
\makeatother
\section{Iterative marginal-value supervision}
\label{app:rsi}

The iterative study tests whether delegation supervision should change as
the manager changes. Its first distilled checkpoint is denoted $S_1$;
$S_k$ denotes a round-$k$ SFT model, and $G_k$ a model after the corresponding
FA-GRPO step. The static condition reuses initial trajectory labels, whereas
the dynamic condition refreshes them with later models. The SFT-only and
SFT+FA-GRPO conditions compare iterative supervised training without and
with an intervening reinforcement-learning update. The main text emphasizes SFT-only comparisons.
The numerical thresholds for retaining FA-GRPO updates and the Success comparator's trajectory
selection rule are unspecified; these conditions provide additional operating
points and do not identify the causal effect of either selection rule.

\paragraph{Finite-action reinforcement learning.}
In the SFT+FA-GRPO condition, each SFT round is followed by a
Finite-Action GRPO update, adapting Group Relative Policy Optimization
\citep{shao2024deepseekmath} to the manager's finite action space.
The manager's draft is one of the question's
choice keys. Its routing action is commitment or a call to an available
Extractor, Reasoner, or Verifier: at most four actions
(Equation~\ref{eq:actions}). FA-GRPO computes probabilities for the finite
action set and uses them to calculate group-relative advantages directly,
instead of estimating group statistics from sampled responses.
Conditional on the state and action returns, these probability-weighted
statistics are the infinite-group limit of their sampled estimates.
This removes Monte Carlo noise from action-group estimation; it does
not imply that every source of training variability disappears.
Refinement updates the manager, while the next dynamic collection
reassesses which calls help its revised candidates.

\subsection{Accuracy and call frequency across rounds}
\label{app:rsi-results}

\begin{figure}[t]
\centering
\includegraphics[width=0.94\textwidth]{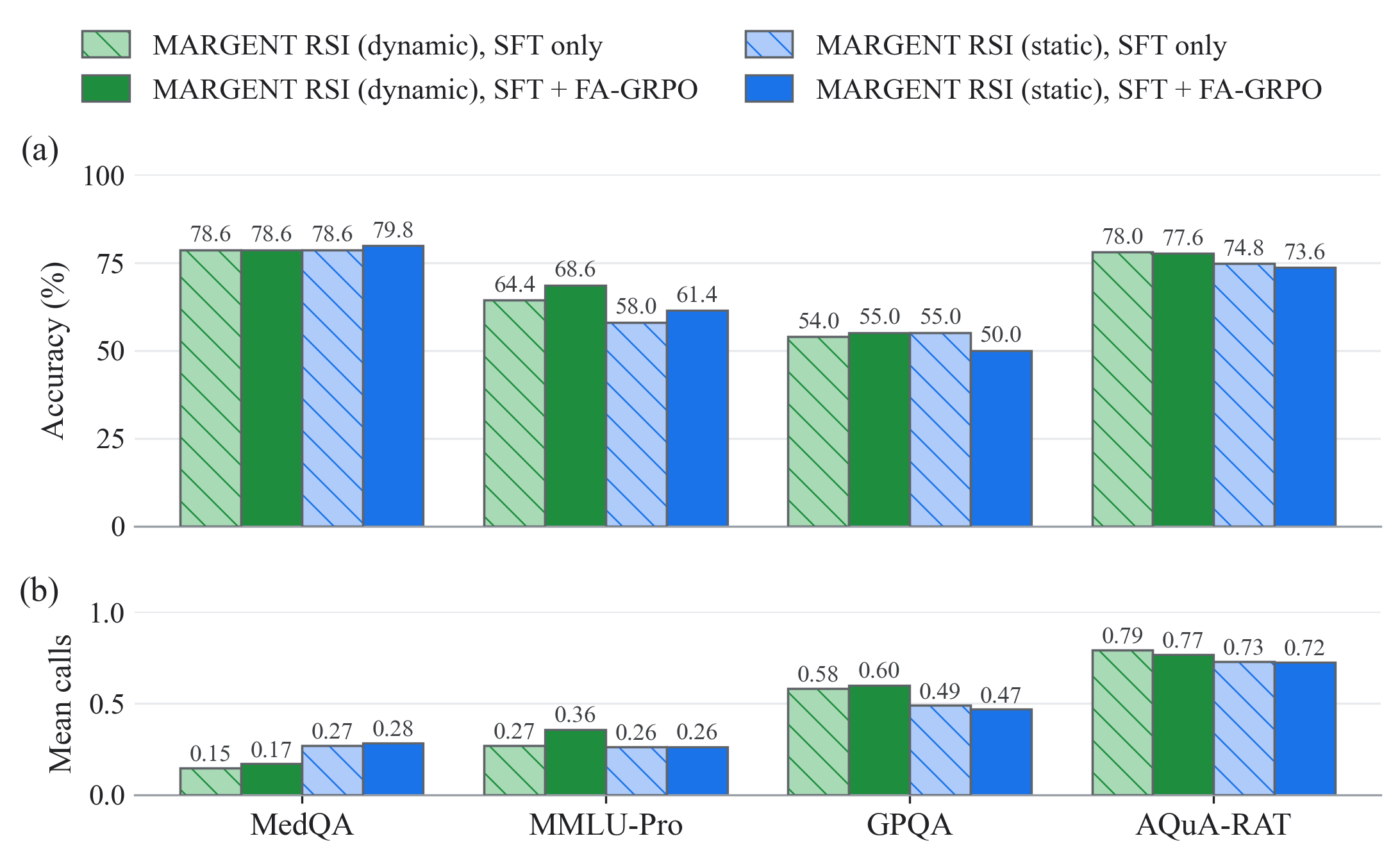}
\caption{Round-three accuracy and mean calls for static and dynamic
supervision, with SFT alone or with Finite-Action GRPO (FA-GRPO) after
each SFT round. Table~\ref{tab:rsi-results} gives the exact values.
Dynamic supervision raises MMLU-Pro accuracy
in both conditions; effects on other tasks and call counts differ.
Each bar represents a single run, and GPQA also serves for development.}
\label{fig:rsi-comparison}
\end{figure}

Table~\ref{tab:rsi-results} reports each condition with its own call count.
Figure~\ref{fig:rsi-comparison} visualizes the round-three comparison.
The direct-answer baseline emits an option letter without tools. The base
system uses the untrained model as manager with the same sub-agents;
unparseable answers count as incorrect. These baselines differ from the
pre-call candidate of a trained manager in Table~\ref{tab:test}. The RSI
$S_1$ is the starting checkpoint for the iterative comparisons, not the
single-pass operating point in that table.

\begin{table}[!t]
\centering\small\setlength{\tabcolsep}{4pt}
\begin{tabular*}{\textwidth}{@{\extracolsep{\fill}}llrrrrrrrr@{}}
\toprule
& & \multicolumn{2}{c}{MedQA} & \multicolumn{2}{c}{MMLU-Pro} & \multicolumn{2}{c}{GPQA} & \multicolumn{2}{c}{AQuA-RAT} \\
\cmidrule(lr){3-4}\cmidrule(lr){5-6}\cmidrule(lr){7-8}\cmidrule(lr){9-10}
Policy & Round & Acc. & Calls & Acc. & Calls & Acc. & Calls & Acc. & Calls \\
\midrule
Base, letter only & -- & 74.6 & 0.00 & 53.0 & 0.00 & 45.0 & 0.00 & 41.7 & 0.00 \\
Base system & -- & \textbf{82.8} & 2.98 & 69.0 & 2.51 & 39.0 & 2.53 & 78.3 & 1.62 \\
\midrule
$S_1$ & 1 & 78.8 & 0.37 & 63.6 & 0.35 & 54.0 & 0.52 & 77.2 & 0.78 \\
\midrule
\multicolumn{10}{l}{\textit{SFT + FA-GRPO}} \\
Static & 3 & 79.8 & 0.28 & 61.4 & 0.26 & 50.0 & 0.47 & 73.6 & 0.72 \\
Dynamic & 3 & 78.6 & 0.17 & 68.6 & 0.36 & 55.0 & 0.60 & 77.6 & 0.77 \\
Success & 3 & 80.2 & 0.99 & \textbf{71.8} & 1.00 & \textbf{58.0} & 1.00 & \textbf{82.7} & 1.00 \\
\midrule
\multicolumn{10}{l}{\textit{SFT only}} \\
Static & 3 & 78.6 & 0.27 & 58.0 & 0.26 & 55.0 & 0.49 & 74.8 & 0.73 \\
Dynamic & 3 & 78.6 & 0.15 & 64.4 & 0.27 & 54.0 & 0.58 & 78.0 & 0.79 \\
Static & 5 & 81.0 & 0.37 & 58.0 & 0.25 & -- & -- & 77.2 & 0.76 \\
Dynamic & 5 & 77.4 & 0.17 & 61.4 & 0.30 & -- & -- & 71.7 & 0.72 \\
\bottomrule
\end{tabular*}
\caption{RSI evaluation accuracy (\%) and sub-agent calls per question, with
single runs on MedQA (500), MMLU-Pro (500), GPQA (100), and AQuA-RAT (254).
A dash means the condition was not run. Bold marks the highest accuracy per
task. FA-GRPO updates are retained only if they pass development-set selection;
none of the seven proposed MedQA updates is retained. GPQA's evaluation
pool also serves for development (Appendix~\ref{app:details}).}
\label{tab:rsi-results}
\end{table}

Dynamic re-collection improves MMLU-Pro at round three, but its effects on
other tasks differ. The Success comparator uses approximately one call per
question and achieves the highest accuracy on three tasks. It occupies a
different accuracy--call operating point from the lower-call dynamic
condition; higher accuracy alone does not establish more selective delegation.

Relative to round three, dynamic SFT loses accuracy at round five
on all three tasks evaluated at both rounds.
Static SFT improves on MedQA and AQuA-RAT but remains unchanged on
MMLU-Pro. Round count is therefore not a proxy for policy quality.

\subsection{What changes when trajectory labels are refreshed?}
\label{app:rsi-labels}

The label controls in Table~\ref{tab:rsi-labels} hold the learner's starting
point fixed. Panel A applies one SFT update from the same $S_1$ using one
label set at a time. This separates the information in later collections
from the accumulation of sequential manager updates. Panel B re-collects
labels on the same questions before and after FA-GRPO; it belongs to the
SFT+FA-GRPO condition and uses a separate collection from Panel A.

\begin{table}[!t]
\centering\small\setlength{\tabcolsep}{5pt}
\begin{tabular*}{\textwidth}{@{\extracolsep{\fill}}lcccc@{}}
\toprule
\multicolumn{5}{l}{\textit{A. One SFT update from the same $S_1$: accuracy / calls}} \\
\midrule
Training labels & MedQA & MMLU-Pro & GPQA & AQuA-RAT \\
\midrule
$S_1$ (no extra training) & 79.0 / 0.37 & 62.5 / 0.32 & 53.0 / 0.62 & 73.2 / 0.79 \\
R1 labels (static) & 78.0 / 0.25 & 61.5 / 0.26 & 55.0 / 0.69 & 72.4 / 0.74 \\
R2 labels, from $S_1$ & 79.0 / 0.29 & 56.5 / 0.11 & 53.0 / 0.62 & 72.8 / 0.78 \\
R3 labels, from $S_2$ & 76.5 / 0.09 & 63.0 / 0.23 & 52.0 / 0.56 & 73.6 / 0.81 \\
R4 labels, from $S_3$ & 79.0 / 0.19 & 64.0 / 0.23 & -- & 77.2 / 0.80 \\
R5 labels, from $S_4$ & 76.0 / 0.20 & 63.5 / 0.21 & -- & 78.7 / 0.90 \\
\midrule
\multicolumn{5}{l}{\textit{B. Labels from the same questions before / after FA-GRPO: accuracy}} \\
\midrule
Round-1 model, $S_1/G_1$ & -- & -- & 54.0 / 58.0 & 72.4 / 69.3 \\
Round-2 model, $S_2/G_2$ & -- & 65.0 / 65.0 & -- & 75.6 / 74.4 \\
\bottomrule
\end{tabular*}
\caption{Development accuracy (\%) and calls per question after training
once from $S_1$ on a label set. Development sizes are MedQA 200, MMLU-Pro
200, GPQA 100, and AQuA-RAT 254. A dash means labels were not collected.
Panel B uses the SFT+FA-GRPO condition; its $S_k$ labels are separate from
Panel A's collections.}
\label{tab:rsi-labels}
\end{table}

\begin{table}[!t]
\centering\small\setlength{\tabcolsep}{4pt}
\begin{tabular*}{\textwidth}{@{\extracolsep{\fill}}lcccc@{}}
\toprule
\multicolumn{5}{l}{\textit{A. Original MARGENT: MedQA development, three training seeds}} \\
\midrule
& Seed 1 & Seed 2 & Seed 3 & Mean $\pm$ SD \\
\midrule
Accuracy (\%) & 80.5 & 81.5 & 79.5 & $80.5\pm1.0$ \\
Questions with a call (\%) & 52.5 & 55.5 & 47.0 & $51.7\pm4.3$ \\
\midrule
\multicolumn{5}{l}{\textit{B. Paired evaluation contrasts: accuracy difference in points ($p$)}} \\
\midrule
Contrast & MedQA & MMLU-Pro & GPQA & AQuA-RAT \\
\midrule
Dynamic $-$ Static (R3 SFT only) & 0.0 (1.00) & $+6.4$ ($<0.001$) & $-1.0$ (0.83) & $+3.1$ (0.19) \\
Dynamic: with $-$ without FA-GRPO (R3) & 0.0 (1.00) & $+4.2$ (0.003) & $+1.0$ (0.78) & $-0.4$ (0.93) \\
Dynamic: R5 $-$ R3 (SFT only) & $-1.2$ (0.33) & $-3.0$ (0.04) & -- & $-6.3$ ($<0.001$) \\
$S_1$ twice (FA-GRPO run $-$ SFT run) & $+0.4$ (0.28) & $-0.4$ (0.28) & 0.0 (1.00) & $-0.4$ (0.74) \\
\bottomrule
\end{tabular*}
\caption{Training-seed variation and paired uncertainty. Panel A uses depth
two, 400 collection questions, and $\rho=3$; SD is the sample standard
deviation across seeds. Panel B uses single RSI runs and two-sided paired
bootstrap tests (10,000 resamples, unadjusted). A dash indicates no round-five
condition.}
\label{tab:rsi-stats}
\end{table}

Later labels can contain useful supervision without improving every task.
On AQuA-RAT, R4 and R5 labels yield 77.2\% and 78.7\%, compared with 73.2\%
without another update. On MMLU-Pro, R2 labels reduce accuracy to 56.5\%,
whereas R4 labels reach 64.0\%. MedQA accuracy does not exceed its starting value of 79.0\%. Labels collected after FA-GRPO also have mixed effects in
Panel B. The effect of refreshed labels depends on the collection model,
the task, and subsequent optimization.

\subsection{Seed variation and paired comparisons}
\label{app:rsi-stats}

Table~\ref{tab:rsi-stats} separates two forms of uncertainty. Panel A
reports three training seeds for the original MedQA development setting;
it does not replicate the RSI conditions. Panel B reports paired comparisons
within single RSI runs, using a two-sided paired bootstrap with 10,000
resamples and unadjusted $p$-values. These comparisons measure uncertainty
across examples, not across independently trained RSI models.

The paired comparisons describe MMLU-Pro's round-three gains within the
evaluated runs. They are exploratory and do not cover all model-selection
decisions or training variation. The two $S_1$ evaluations differ by up to
0.4 points; greedy decoding alone does not establish identical predictions
across serving conditions. These discrepancies cannot be interpreted as
training-seed uncertainty or evidence of an FA-GRPO effect.

\subsection{Inference token use}
\label{app:rsi-cost}

\begin{table}[!ht]
\centering\small\setlength{\tabcolsep}{3pt}
\begin{tabular}{lrrr}
\toprule
& \multicolumn{2}{c}{Tokens / question} & Accuracy \\
\cmidrule(lr){2-3}
Task & Base & $S_1$ & Base $\to S_1$ \\
\midrule
MedQA & 11,770 & 2,222 & $82.8\to78.8$ \\
MMLU-Pro & 9,545 & 2,373 & $69.0\to63.6$ \\
GPQA$^\dagger$ & 10,098 & 2,807 & $39.0\to54.0$ \\
AQuA-RAT & 5,310 & 3,180 & $78.3\to77.2$ \\
\bottomrule
\end{tabular}
\caption{Inference tokens (input plus output) and accuracy (\%) in the
iterative study. Base is the untrained manager with the same sub-agent
pool, not forced-all. $^\dagger$GPQA is also used for development.
Offline collection and training are outside this metric.}
\label{tab:tokens-main}
\end{table}

Token savings in Figure~\ref{fig:rsi-tokens} exclude offline collection
and training. They do not preserve accuracy on every task
(Table~\ref{tab:rsi-results}): MedQA's dynamic condition uses fewer tokens
but achieves 78.6\% accuracy versus the base system's 82.8\%.

\paragraph{Computational cost.}
Calls and tokens do not measure latency, which depends on hardware, batching,
caching, and sequential dependencies. The matched single-pass comparisons
lack component-level token counts, latency, GPU-hours, and monetary costs.
For offline collection-and-training cost $C_{\mathrm{offline}}$ and
per-query deployment costs $c_b>c_p$, break-even requires
$C_{\mathrm{offline}}/(c_b-c_p)$ queries, common cost units, and an accuracy requirement.

\clearpage
\raggedbottom
\section{Prompt templates}
\label{app:prompts}

We present domain-neutral versions of the core role prompts, each with
an example input and response based on the same AQuA-RAT question
\citep{ling2017aqua}.
The examples illustrate the interface and were not used as few-shot
messages during evaluation. Auxiliary confidence fields are omitted.
The reference answer is not supplied to the agents.

\begin{promptbox}[breakable=false]{Manager: delegation and commitment}
You are a manager solving a multiple-choice question.\par
\textbf{Tools.} The Extractor identifies relevant facts; the Reasoner
analyzes the alternatives; the Verifier audits your current answer. Pass
your candidate's choice key to the Verifier.\par
\textbf{Decision.} Before each delegate-or-commit decision, state your best answer
as \texttt{DRAFT\_ANSWER\_\textless{}key\textgreater{}}. Call another tool
only if it might change your draft. You may use zero to three tools, each
at most once. Stop when further calls are unlikely to improve the answer.\par
\textbf{Output.} Use the native tool interface for calls. When ready to
commit, end with \texttt{ANSWER\_\textless{}key\textgreater{}} using one of the
supplied choice keys. Do not put a final answer in a tool-call turn.
\tcblower
\textbf{Example input (AQuA-RAT).}\par
Question: Which listed value is divisible by both 9 and 12?\par
Choices: A: 36; B: 15; C: 17; D: 5; E: 7.\par
Context: empty.\par
Here A--E are option identifiers; \texttt{B} refers to 15.\par
\textbf{Illustrative interaction.}\par
Draft: \texttt{DRAFT\_ANSWER\_B}.\par
Call: \texttt{verifier\_tool} with
\texttt{current\_draft="B"}; the question and choices are already bound
in the tool interface.\par
Tool response: 15 fails both divisibility checks.\par
Revised draft: \texttt{DRAFT\_ANSWER\_A}.\par
Final output: \texttt{ANSWER\_A}.\par
The draft marker records a current hypothesis. The final marker commits
to choice A, corresponding to 36, after one sub-agent call.
\end{promptbox}
\begin{promptbox}[breakable=false]{Extractor: decision-relevant evidence}
You are the Extractor sub-agent.\par
Given the question, choices, and optional context, extract the evidence
and facts needed to distinguish the alternatives.\par
\textbf{Output.} Return only valid JSON containing:\par
\texttt{key\_evidence}: evidence items with text, relevance, and polarity
(support, oppose, or neutral);\par
\texttt{extracted\_facts}: facts from the inputs;\par
\texttt{missing\_info}: information needed but unavailable;\par
\texttt{context\_summary}: a brief context summary.\par
\textbf{Constraints.} If context is empty, set \texttt{key\_evidence} to an
empty list and extract facts from the question stem. Treat all choices
fairly. Do not state the final answer.
\tcblower
\textbf{Example input (AQuA-RAT).}\par
Question: Which listed value is divisible by both 9 and 12?\par
Choices: A: 36; B: 15; C: 17; D: 5; E: 7.\par
Context: empty.\par
\textbf{Illustrative output.}\par
\texttt{\{}\par
\texttt{"key\_evidence": [],}\par
\texttt{"extracted\_facts": ["The value must be divisible by 9 and by 12."],}\par
\texttt{"missing\_info": [],}\par
\texttt{"context\_summary": "No external context."}\par
\texttt{\}}\par
The output extracts the two constraints without choosing an option.
An empty evidence list denotes the absence of external context, not the
absence of facts in the question.
\end{promptbox}

\begin{promptbox}[breakable=false]{Reasoner: neutral reasoning scaffold}
You are the Reasoner sub-agent for multiple-choice reasoning.\par
Given the question, choices, and optional context, provide a short scaffold
of relevant facts, concepts, constraints, and alternatives.\par
\textbf{Output.} Return only valid JSON containing:\par
\texttt{case\_facts} and \texttt{task\_type}: the given facts and kind
of reasoning required;\par
\texttt{decision\_factors} and \texttt{knowledge\_slots}: the distinctions
and knowledge needed;\par
\texttt{candidate\_considerations}: one entry per choice, with
\texttt{choice\_key}, \texttt{relevant\_if}, and
\texttt{less\_relevant\_if};\par
\texttt{missing\_information}: unresolved information needs.\par
\textbf{Constraints.} Cover every choice with neutral, conditional
considerations. Do not identify the correct choice or state a final answer.
\tcblower
\textbf{Example input (AQuA-RAT).}\par
Question: Which listed value is divisible by both 9 and 12?\par
Choices: A: 36; B: 15; C: 17; D: 5; E: 7.\par
Context: empty.\par
\textbf{Illustrative output excerpt.}\par
\texttt{\{}\par
\texttt{"task\_type": "quantitative\_reasoning",}\par
\texttt{"decision\_factors": ["Both divisibility requirements must hold."],}\par
\texttt{"knowledge\_slots": ["Divisibility requires a zero remainder."],}\par
\texttt{"candidate\_considerations": [}\par
\texttt{\{"choice\_key": "A",}\par
\texttt{"relevant\_if": ["The value is divisible by both 9 and 12."],}\par
\texttt{"less\_relevant\_if": ["Either division has a nonzero remainder."]\}]}\par
\texttt{\}}\par
Key A refers to 36. The complete response includes conditional entries
for B--E as well. This excerpt states a test to apply, without evaluating
which option passes or supplying an \texttt{ANSWER} marker.
\end{promptbox}

\begin{promptbox}[breakable=false]{Verifier: candidate-conditioned audit}
You are the Verifier sub-agent.\par
Given the question, choices, and optional context, identify relevant
principles, concrete reasoning checks, and common mistakes. If a candidate
answer is supplied, audit that specific hypothesis.\par
\textbf{Output.} Return only valid JSON containing:\par
\texttt{relevant\_principles}: principles and their sources;\par
\texttt{checks}: checks with a status (pass, fail, or unclear) and a note;\par
\texttt{potential\_errors}: possible reasoning mistakes;\par
\texttt{candidate\_answer\_audit}: a brief assessment of support for the
candidate, or ``no candidate provided'';\par
\texttt{uncertainty\_notes}: unresolved issues.\par
\textbf{Constraints.} Principles must apply regardless of which choice is
correct. Assess the candidate without stating the final answer.
\tcblower
\textbf{Example input (AQuA-RAT).}\par
Question: Which listed value is divisible by both 9 and 12?\par
Choices: A: 36; B: 15; C: 17; D: 5; E: 7.\par
Context: empty. Candidate key: \texttt{B}, meaning 15.\par
\textbf{Illustrative output excerpt.}\par
\texttt{\{}\par
\texttt{"checks": [}\par
\texttt{\{"check": "Divisible by 9", "status": "fail", "note": "15 mod 9 = 6"\},}\par
\texttt{\{"check": "Divisible by 12", "status": "fail", "note": "15 mod 12 = 3"\}],}\par
\texttt{"candidate\_answer\_audit": "The supplied candidate fails both checks."}\par
\texttt{\}}\par
The audit evaluates candidate B without naming a replacement choice.
The manager uses this evidence to revise its answer and decide whether
to commit.
\end{promptbox}

\end{document}